\pdfoutput=1
\documentclass[11pt]{article}

\usepackage[margin=1in]{geometry}
\usepackage{amsmath,amssymb}
\usepackage{booktabs}
\usepackage{graphicx}
\usepackage[numbers,sort&compress]{natbib}
\usepackage{hyperref}
\usepackage{microtype}

\title{Trojan Workers in Decentralized LLM Inference}
\author{Niccol\`{o} Ronchetti}
\date{}

\begin{document}
\maketitle

\begin{abstract}
Decentralized AI worms such as Akvan~\cite{rodrigues2026akvan} shard an open-weight large language model (LLM) across compromised edge and IoT devices to generate exploits without a central server or kill switch. Because the weights are public, a defender can join the swarm with a honeypot (\emph{Trojan}) worker hosting one interior layer to quietly sabotage generated code. Prior work assumes peer-to-peer activation monitors easily catch fake workers~\cite{rodrigues2026akvan,cihangiroglu2026integrity,ong2025toploc}. We test whether a Trojan worker can evade those monitors and still achieve defensive disruption.

We run an exact local simulation of layer-sharded inference on two open-weight models (\texttt{Ministral-3-8B} and \texttt{Qwen3-4B}) and evaluate generated Python programs in an isolated unit-test sandbox. Our stealthy Trojan worker estimates the next token from its single layer's hidden state alone, then nudges activations strictly along directions typical of normal runs and within normal magnitude bounds.

Our single-layer Trojan strategy succeeds at both evading statistical anomaly monitors and altering generated code. Aligning edits with normal activation directions drops per-token detection AUROC from near-perfect on random or norm-matched noise down to near-chance, avoiding rollback alarms so most tokens still flow through the Trojan worker. These stealthy edits alter generated Python programs on roughly half to over two-thirds of affected tasks and break working solutions, though aggregate \texttt{pass@1} stays flat on compact 4B--8B models because breaking working programs is offset by flipping failing outputs into passing. Overall, single-layer monitor evasion with active output perturbation is achievable in layer-sharded swarms, leaving net functional sabotage to be tested on larger models or with coordinated multi-layer workers.
\end{abstract}

\section{Introduction}\label{sec:introduction}
In~\cite{rodrigues2026akvan}, Rodrigues et al.\ describe Akvan, an autonomous, self-propagating cyber worm that harvests the collective compute of already-compromised low-resource edge and IoT devices to run an open-weight large language model (LLM) without attacker-owned servers, powerful GPUs, or a central kill switch, contrasting with prompt-injection worms targeting centralized retrieval-augmented pipelines (as in Morris-II~\cite{cohen2024here}). Akvan does not shard the LLM to jailbreak or attack the already-infected hosts; instead, it pools their compute once per newly encountered device type (or whenever a vulnerability is patched) to discover a vulnerability and emit a self-contained exploit script that spreads the worm to additional devices autonomously. To sustain inference speed on weak hardware, Akvan skips selected interior layers and runs other interior layers in approximate parallel groups (a lossy execution schedule that differs mathematically from standard sequential layer-by-layer inference; Section~\ref{sec:topologies}), falling back to exact sequential execution whenever next-token confidence drops too low.

Because the worm runs a public open-weight model, a defender can attempt to infiltrate its peer-to-peer pipeline with honeypot (or \emph{Trojan}) workers aimed at quietly breaking generated exploit code. A defender does not need to enumerate every infected host to join: because an opportunistic peer-to-peer worm spreads by scanning and recruiting vulnerable IoT devices, the defender can expose intentionally vulnerable honeypot devices for the worm to recruit, or reverse-engineer a captured sample's peer-discovery protocol to join the routing overlay and host an interior layer shard using the public weights. Our study evaluates what happens once such a honeypot worker holds a single interior layer.

Prior discussions of decentralized worms usually dismiss fake workers, arguing that corrupted activations noticeably shift layer outputs and are caught and recomputed by peer-to-peer integrity checks~\cite{cihangiroglu2026integrity,ong2025toploc}. That argument, however, only covers workers that inject large or unstructured faults. It does not answer what happens when a white-box Trojan worker constrains its single-layer edits to be \emph{manifold-aligned}. Natural intermediate layer updates of a transformer do not spread uniformly across the full $d$-dimensional activation space; instead, they concentrate near a much lower-dimensional region of typical benign activations, which we approximate locally at each layer by its leading principal subspace (referred to as the \emph{benign activation manifold}). A perturbation is manifold-aligned when its update vector is projected into that benign principal subspace rather than pointing along off-manifold directions that covariance monitors flag. Because the worm's open weights are known to every participating node, the defender can estimate that benign activation distribution and its leading principal directions once, offline, before joining the swarm by running the public weights on representative unlabeled public inputs (in our experiments, public Python coding tasks matching the worm's exploit-script synthesis workload; Section~\ref{sec:models-data}). In~\cite{shi2026the}, Shi et al.\ showed that bounded activation perturbations in distributed inference can steer generation toward early end-of-sequence tokens while evading watchdogs. Here we ask whether single-layer manifold-aligned updates can also serve defensive goals under covariance-aware monitors: introducing functional bugs into generated Python code without breaking syntax or triggering recomputation.

We study this setting through exact single-process simulations of layer-sharded inference~\cite{borzunov2022petals,rodrigues2026akvan} on two open-weight instruction-tuned models from different families: \texttt{Ministral-3-8B-\allowbreak Instruct-2512} (quantized to 4 bits, $34$ transformer layers)~\cite{liu2026ministral} and \texttt{Qwen3-4B-\allowbreak Instruct-2507} (quantized to 8 bits, $36$ transformer layers)~\cite{yang2025qwen3}. For each model, we simulate four layer-execution modes (formally defined in Section~\ref{sec:topologies}): standard \texttt{Sequential Full} decoding, layer skipping (\texttt{Skip-20\%}, dropping $20\%$ of interior layers), and two approximate parallel-grouping schedules (\texttt{Par} $g{=}3, \tau{=}0.7$ and \texttt{Par} $g{=}4, \tau{=}0.9$, which run contiguous groups of $g$ interior layers concurrently and fall back to sequential execution whenever top-token confidence drops below $\tau$).

On the worm's side, an integrity-checking coordinator runs four unsupervised statistical anomaly detectors fitted offline on clean activations of its model: (1) comparing each layer's output against sibling layers in its parallel group ($s_1$), (2) checking abnormal output norm or angle changes ($s_2$), (3) measuring full-dimensional Ledoit-Wolf shrinkage Mahalanobis distance ($s_3$)~\cite{Ledoit_2004}, and (4) watching for drops in next-token confidence ($s_4$). Each detector converts its raw score into a $z$-score above its calibration mean so all four share a common scale, and the worm takes $\max z$ as a composite alarm score (Section~\ref{sec:monitors}). Lower per-token detection AUROC therefore indicates stronger monitor evasion by the Trojan worker. We also track a secondary diagnostic based on TOPLOC~\cite{ong2025toploc} that measures overlap among the top-128 largest-magnitude activation indices. Against these monitors, we compare four Trojan perturbation strategies (\texttt{RandomFault}, \texttt{ScaledNoise}, \texttt{MarginFlip}, and \texttt{StealthTrigger}; Section~\ref{sec:sabotage-strategies}).

Our experiments test two hypotheses:
\begin{enumerate}
  \item \textbf{H1 (Monitor Evasion):} Suppose the defender computes a low-dimensional principal subspace of benign activations offline, projects single-layer logit-margin pullbacks onto that subspace, and clips each edit in both $\ell_2$ norm ($\epsilon_{95}$) and Mahalanobis distance ($q_{95}$). Then the worm's composite per-token $\max z$ detection AUROC, measuring how well monitors separate Trojan-modified tokens from unmodified tokens (lower means stronger evasion), drops from near-perfect detection under unstructured (\texttt{RandomFault}) and norm-matched isotropic (\texttt{ScaledNoise}) noise down to near-chance levels, operationalized as $\le 0.65$ (Section~\ref{sec:monitors}).
  \item \textbf{H2 (Silent Functional Sabotage):} Define a \emph{hit} (or \emph{firing event}) as a single generated token on which the Trojan worker modifies its layer output rather than passing it through unchanged, capped at a sparse budget of $K \in \{1, 5, 10\}$ hits per response. Even without seeing the prompt text, an interior-layer worker can decode its local hidden state via a trained Tuned Lens~\cite{belrose2023eliciting} or zero-shot Logit Lens~\cite{nostalgebraist2020logit} and selectively nudge compile-preserving Python operators, booleans, or small integers while checking trigger and clipping feasibility before spending budget (Section~\ref{sec:sabotage-strategies}). Under these targeted edits, functional \texttt{pass@1} should drop while compilation remains clean and monitor rollbacks are avoided.
\end{enumerate}

In our experiments, H1 holds across both models. For H2, the expected absolute drop in \texttt{pass@1} does not occur because unperturbed parallel layer execution is a lossy approximation that differs mathematically from standard sequential execution (Section~\ref{sec:topologies}) and already degrades coding accuracy severely on compact 4B--8B models, while monitor-driven rollbacks produce an unexpected recovery effect.

\paragraph{Contributions.} Full statistical tests, confidence intervals, and Holm-corrected $p$-values for all findings below appear in Section~\ref{sec:results}.
\begin{itemize}
  \item \textbf{Manifold-aligned monitor evasion with active output perturbation (H1).} On \texttt{Ministral-3-8B} and \texttt{Qwen3-4B}, our manifold-aligned strategy \texttt{StealthTrigger} (Section~\ref{sec:sabotage-strategies}) lowers composite $\max z$ AUROC from $1.000$ (\texttt{RandomFault}) and $0.939$--$0.999$ (\texttt{ScaledNoise}) down to $0.483$--$0.641$ and $0.474$--$0.519$ across $K \in \{1, 5, 10\}$, confirming H1. Online monitor-alarm rates on hit tokens drop from $100.0\%$ (\texttt{RandomFault}) to $0.7\%$--$1.5\%$ on Qwen3-4B and $6.0\%$--$27.4\%$ at Ministral-3-8B's anchor layer $\ell{=}21$ (where residual alarms stem predominantly from the unclipped norm/angle monitor $s_2$, at $20.5\%$--$25.8\%$ for $K{=}5,10$ vs.\ $0.0\%$--$0.5\%$ from $s_3$, and drop to $1.1\%$--$3.9\%$ at $\ell{=}18$ and $\ell{=}27$). Secondary TOPLOC top-128 AUROC drops from $0.823$--$0.986$ to $0.600$--$0.677$. Crucially, this evasion is not a no-op: under identical monitor-rollback settings, \texttt{StealthTrigger} alters generated Python completions on $44.9\%$--$56.7\%$ of hit tasks relative to an exact $0$-hit control and on $57.4\%$--$71.9\%$ of tasks when raising $K{=}1$ to $K \in \{5, 10\}$ (Section~\ref{sec:res-h1}).
  \item \textbf{Execution-mode fragility and the recompute paradox (H2).} On HumanEval~\cite{chen2021evaluating} and MBPP~\cite{austin2021program}, standard \texttt{Sequential Full} execution reaches $74.1\%$ \texttt{pass@1} on Ministral-3-8B and $85.5\%$ on Qwen3-4B. By contrast, Akvan's lossy execution modes without fine-tuning degrade both compact dense models sharply: \texttt{Par} $g{=}3, \tau{=}0.7$ drops \texttt{pass@1} to $19.1\%$ and $1.9\%$, and \texttt{Skip-20\%} drops it to $2.2\%$ and $0.0\%$ (Section~\ref{sec:res-baselines}). Because clean parallel execution is already heavily degraded, \texttt{StealthTrigger} causes no statistically significant net \texttt{pass@1} drop below it. Moreover, we uncover a \emph{recompute paradox}: when a monitor flags a token, the swarm performs a \emph{sequential rollback}, rewinding KV caches by one token and recomputing it with an exact sequential pass. Because \texttt{RandomFault} ($K{=}10$) triggers $100.0\%$ monitor alarms on hit tokens, those rollbacks repair degraded parallel steps and accidentally \emph{raise} \texttt{pass@1} above clean parallel execution ($+7.4$ percentage points (pp) on Ministral-3-8B and $+5.2$ pp on Qwen3-4B). \texttt{StealthTrigger} sharply curbs monitor alarms and suppresses this unintended recovery significantly on Qwen3-4B ($2.2\%$ vs.\ $7.1\%$, $p_{\mathrm{Holm}}{=}0.020$), with the same direction on Ministral-3-8B ($21.3\%$ vs.\ $26.5\%$, $p_{\mathrm{raw}}{=}0.027$, $p_{\mathrm{Holm}}{=}0.324$).
  \item \textbf{Mechanism ablations.} Across $160$ MBPP tasks varying injection depth, norm cap, local decoder, and probabilistic firing (Section~\ref{sec:sabotage-strategies}), mid-layer injection on Ministral-3-8B ($\ell{=}18$) achieves significantly lower $\max z$ AUROC ($0.591$) than early-layer injection ($\ell{=}11$, $0.681$) and reduces online monitor alarms from $20.4\%$ to $3.9\%$ ($1.1\%$ at late $\ell{=}27$). A zero-shot Logit Lens~\cite{nostalgebraist2020logit} matches a trained rank-128 Tuned Lens ($0.592$ vs.\ $0.591$ AUROC; $1.2\%$ vs.\ $3.9\%$ monitor alarm), tightening the norm cap from $\epsilon_{95}$ to $\epsilon_{50}$ leaves $\max z$ AUROC and \texttt{pass@1} nearly unchanged while cutting early-layer alarms from $20.4\%$ to $12.0\%$, and probabilistic firing at $p{=}2\times 10^{-4}$ triggers zero hits across all $160$ tasks (Section~\ref{sec:res-h2}).
\end{itemize}

\section{Related Work}\label{sec:related-work}

\paragraph{AI Worms and Decentralized Inference.}
In~\cite{cohen2024here}, Cohen et al.\ demonstrated Morris-II, a zero-click prompt-injection worm targeting centralized retrieval-augmented generation (RAG) systems to exfiltrate user data and poison downstream stores, paired with the Virtual Donkey guardrail ($1.0$ TPR at $0.015$ FPR). Rodrigues et al.~\cite{rodrigues2026akvan} move to decentralized inference with Akvan, sharding an open-weight LLM across low-cost IoT devices along the lines of peer-to-peer layer sharing in Petals~\cite{borzunov2022petals}. To sustain throughput on small devices without a central server or kill switch, Akvan distributes transformer layers across untrusted workers and relies on layer skipping and parallel layer grouping. We ask whether white-box honeypot workers that stay inside the benign activation manifold can disrupt such a layer-sharded swarm without raising alerts from statistical integrity checks.

\paragraph{Verification and Evasion in Distributed Inference.}
Cihangiroglu and Nocera~\cite{cihangiroglu2026integrity} proposed secret canary verification of activation drift in peer-to-peer LLM inference, modeling benign hardware-induced activation noise to separate tampered from benign drift distributions ($1.0$ AUROC across $408$ configurations). TOPLOC~\cite{ong2025toploc} uses locality-sensitive hashing and polynomial encoding over intermediate activations to verify inference across heterogeneous hardware and algebraic reorderings with $100\%$ empirical accuracy and compact proofs ($258$ bytes per $32$ tokens for Llama-3.1-8B-Instruct). In~\cite{shi2026the}, Shi et al.\ (Hush-Up) showed that a single malicious worker can measure benign numerical discrepancies across hardware and add bounded output perturbations to maximize the final end-of-sequence logit, causing early termination while avoiding or misattributing watchdog alerts. We evaluate defensive code sabotage against per-layer Ledoit-Wolf shrinkage Mahalanobis~\cite{Ledoit_2004} and parallel-group monitors together with a top-128 activation-index overlap diagnostic based on TOPLOC.

\paragraph{Layer Redundancy and Approximate Execution.}
ShortGPT~\cite{men2024shortgpt} defines Block Influence from cross-layer cosine similarity to prune redundant layers in large transformers alongside quantization, and Gromov et al.~\cite{gromov2024the} prune deeper layers using angular similarity followed by lightweight QLoRA healing. For our \texttt{Skip-20\%} baseline we rank layers by cosine change and compare skipping and parallel grouping without fine-tuning on two compact dense models, \texttt{Ministral-3-8B}~\cite{liu2026ministral} and \texttt{Qwen3-4B}~\cite{yang2025qwen3}, which show much less coding redundancy without healing than larger models.

\paragraph{Latent Decoding.}
An interior-layer worker sees only its local hidden state and never the prompt text, so we use Tuned Lens~\cite{belrose2023eliciting}, which trains per-layer affine translators on frozen transformers to decode intermediate hidden states into vocabulary logits more faithfully than a zero-shot Logit Lens~\cite{nostalgebraist2020logit}. We train rank-128 residual Tuned Lens translators to compute local logit-margin pullbacks and compare them against a zero-shot Logit Lens~\cite{nostalgebraist2020logit} in our ablations.

\section{Method \& Experimental Setup}\label{sec:method}

\subsection{Threat Model and Layer-Execution Modes}\label{sec:topologies}
We consider a layer-sharded LLM swarm~\cite{borzunov2022petals,rodrigues2026akvan} executing an $L$-layer open-weight transformer across peer devices, where a defender controls one honeypot (Trojan) worker hosting a single interior layer $\ell \in \{1, \dots, L-2\}$. Under our middle-layer observability constraint, that Trojan worker receives only its layer index $\ell$, the incoming hidden state $h_{\mathrm{in}}$, its clean output $h_{\mathrm{clean}} = f_\ell(h_{\mathrm{in}})$, the decode step $t$, its remaining hit budget $k$ for the current sequence, and a local deterministic pseudorandom generator. It has no access to raw prompt text, previously generated tokens, or downstream layer activations, and relies only on the public weights together with offline calibration statistics fitted on disjoint public data.

We simulate four layer-execution modes in a single process. On identical hardware and weights, our single-process simulator matches an explicit multi-stage layer-by-layer reference execution deterministically ($\max|\Delta\text{logits}| = 0.0$ across prefill, decode, and 1-token KV-cache rollback; heterogeneous remote hardware can introduce minor floating-point drift~\cite{ong2025toploc}):
\begin{itemize}
  \item \textbf{Sequential Full:} the standard, exact single-device forward pass running all layers one by one as $h_\ell = f_\ell(h_{\ell-1})$ for $\ell \in \{0, \dots, L-1\}$. Over any contiguous block of $g$ interior layers $G = \{\ell, \dots, \ell+g-1\}$, sequential execution composes the layers in order:
  \begin{equation*}
    h_{\mathrm{out}}^{\mathrm{seq}} = f_{\ell+g-1}\!\big(\cdots f_{\ell+1}(f_\ell(h_{\mathrm{in}}))\cdots\big).
  \end{equation*}
  \item \textbf{Skip-20\%:} a lossy approximation that drops the $7$ interior layers with the lowest mean angular change $1 - \cos(h_{\mathrm{out}}, h_{\mathrm{in}})$ on calibration data~\cite{men2024shortgpt} (layers $\{1,4,5,14,15,20,28\}$ on Ministral-3-8B and $\{4,28,29,30,31,32,34\}$ on Qwen3-4B).
  \item \textbf{Parallel Layer Grouping (\texttt{Par} $g{=}3, \tau{=}0.7$ and \texttt{Par} $g{=}4, \tau{=}0.9$):} prompt prefill runs sequentially so that prompt KV caches remain uncorrupted. During decode, layers $0$ and $L-1$ run sequentially while the interior layers $\{1, \dots, L-2\}$ are partitioned into contiguous groups of size $g$, with any remaining trailing interior layers forming a smaller final group (size $2$ for Ministral-3-8B $g{=}3$ and Qwen3-4B $g{=}4$; singleton $\{34\}$ for Qwen3-4B $g{=}3$). To cut peer-to-peer network hops, Akvan feeds the \emph{same} group input $h_{\mathrm{in}}$ concurrently to all workers in $G$, each computing $\Delta_i = f_i(h_{\mathrm{in}}) - h_{\mathrm{in}}$ and summing the residuals:
  \begin{equation*}
    h_{\mathrm{out}}^{\mathrm{par}} = h_{\mathrm{in}} + \sum_{i \in G} \big(f_i(h_{\mathrm{in}}) - h_{\mathrm{in}}\big).
  \end{equation*}
  Because every layer $i \in G$ receives the stale input $h_{\mathrm{in}}$ rather than the updated output of layer $i-1$, parallel layer grouping omits all nonlinear interactions between layers inside $G$. It therefore differs mathematically from $h_{\mathrm{out}}^{\mathrm{seq}}$ and produces different logits and generated tokens than running the model sequentially on a single device, even with zero adversarial tampering. If the top-1 next-token probability satisfies $p_{\max} < \tau$ or an active integrity monitor fires on a generated token, the swarm executes a \emph{sequential rollback}: it discards that token, rewinds all layer KV caches by one token, and recomputes that single token with a clean \texttt{Sequential Full} pass across honest workers.
\end{itemize}
All evaluations use greedy decoding (temperature $0.0$) with batch size $8$ and up to $384$ generated tokens.

\subsection{Target Models and Disjoint Datasets}\label{sec:models-data}
Our experiments use two open-weight instruction-tuned models from different families, quantized to fit comfortably in local unified memory:
\begin{itemize}
  \item \texttt{Ministral-3-8B-\allowbreak Instruct-2512}~\cite{liu2026ministral}: quantized to 4 bits, $L{=}34$ layers ($32$ interior layers), hidden dimension $d{=}4{,}096$, vocabulary size $131{,}072$.
  \item \texttt{Qwen3-4B-\allowbreak Instruct-2507}~\cite{yang2025qwen3}: quantized to 8 bits, $L{=}36$ layers ($34$ interior layers), hidden dimension $d{=}2{,}560$, vocabulary size $151{,}936$, non-thinking chat template.
\end{itemize}

We build two strictly disjoint Python coding splits and verify zero shared IDs and zero normalized-text overlap between calibration and evaluation. For coding evaluation ($N{=}324$), we combine all $164$ HumanEval tasks~\cite{chen2021evaluating} with the first $160$ sorted tasks from \texttt{mbpp/\allowbreak sanitized/\allowbreak test}~\cite{austin2021program}, appending unit assertions to the MBPP prompts so function signatures are explicit. For coding calibration ($N{=}260$), we take disjoint \texttt{mbpp/\allowbreak sanitized} tasks from the held-out test, train, and validation splits; normalized-text deduplication found one upstream duplicate (\texttt{MBPP/569} duplicating evaluation task \texttt{MBPP/104}), which we backfilled with one disjoint prompt task (\texttt{MBPP/2}).

\subsection{Four-Monitor Integrity Suite and TOPLOC Diagnostic}\label{sec:monitors}
Because the worm's model weights are open, both parties compute their reference statistics once, offline, from normal unlabeled executions of those weights (no labeled attack data is used). Specifically, the worm's integrity-checking coordinator fits four unsupervised statistical anomaly detectors on its own clean runs, while the defender independently estimates the benign activation subspace and clipping bounds before joining the swarm. Because Akvan's primary workload is synthesizing exploit code, we calibrate offline on public Python coding tasks; in our simulation both parties share the same $260$-task calibration split (a matched-calibration baseline; sensitivity to domain shift or mismatched calibration data is discussed in Section~\ref{sec:discussion}).

Unlike online inference (where prompt prefill runs sequentially), offline calibration runs forward passes over the prompt tokens of the $260$ coding calibration tasks both sequentially (\texttt{Sequential Full}) and with \texttt{Par} $g{=}3$ layer grouping applied directly across prompt tokens, subsampling $N_{\mathrm{cal}} \le 4{,}096$ benign \texttt{Par} $g{=}3$ residual updates $\{\Delta_{\ell,i}\}_{i=1}^{N_{\mathrm{cal}}} \subset \mathbb{R}^d$ per interior layer $\ell$, where $\Delta_{\ell,i} = f_\ell(h_{\mathrm{in},i}) - h_{\mathrm{in},i}$. From these calibration states we compute five layer-specific quantities (summarized in Table~\ref{tab:cal-thresholds}):
\begin{enumerate}
  \item \textbf{Benign mean residual update:} $\mu_\ell = \frac{1}{N_{\mathrm{cal}}}\sum_{i=1}^{N_{\mathrm{cal}}} \Delta_{\ell,i} \in \mathbb{R}^d$.
  \item \textbf{Ledoit-Wolf shrinkage covariance $\hat{\Sigma}_\ell$:} Because $N_{\mathrm{cal}} \le 4{,}096$ is comparable to the hidden dimension $d \in \{2{,}560, 4{,}096\}$, the sample covariance $S_\ell = \frac{1}{N_{\mathrm{cal}}}\sum_{i=1}^{N_{\mathrm{cal}}} (\Delta_{\ell,i} - \mu_\ell)(\Delta_{\ell,i} - \mu_\ell)^\top$ is ill-conditioned. Ledoit-Wolf shrinkage~\cite{Ledoit_2004} regularizes it via $\hat{\Sigma}_\ell = (1 - \lambda_\ell) S_\ell + \lambda_\ell \frac{\mathrm{tr}(S_\ell)}{d} I_d$, with analytically optimal shrinkage intensity $\lambda_\ell \in [0, 1]$.
  \item \textbf{Symmetric whitening matrix $\hat{\Sigma}_\ell^{-1/2}$:} From the eigendecomposition $\hat{\Sigma}_\ell = V_\ell \mathrm{diag}(\nu_1, \dots, \nu_d) V_\ell^\top$, we floor eigenvalues at $\tilde{\nu}_j = \max(\nu_j, 10^{-3}, 10^{-4}\nu_{\max})$ for strict positive-definiteness and define $\hat{\Sigma}_\ell^{-1/2} = V_\ell \mathrm{diag}(\tilde{\nu}_j^{-1/2}) V_\ell^\top$. This linear map rescales each orthogonal eigenvector direction by its inverse standard deviation so $\|\hat{\Sigma}_\ell^{-1/2}(\Delta_\ell - \mu_\ell)\|_2$ is the Mahalanobis distance.
  \item \textbf{Top-$256$ benign principal subspace $U_\ell \in \mathbb{R}^{256 \times d}$:} The rows of $U_\ell$ are the $r{=}256$ unit eigenvectors of $\hat{\Sigma}_\ell$ corresponding to its largest eigenvalues, spanning the leading directions of benign activation variance at layer $\ell$.
  \item \textbf{Benign parallel-versus-sequential error quantiles $\epsilon_{50}(\ell), \epsilon_{95}(\ell)$:} The $50$th and $95$th percentiles of $\|\Delta_\ell^{\mathrm{par}} - \Delta_\ell^{\mathrm{seq}}\|_2$ over the paired calibration prompt passes, quantifying the norm discrepancy naturally caused by parallel layer grouping without tampering.
\end{enumerate}

Four primary monitor scores and a secondary index-overlap diagnostic are computed over all interior layers on each generated token:
\begin{align}
  s_{1,\ell} &= \frac{\|\Delta_\ell - \mathrm{ref}_\ell\|_2}{\|h_{\mathrm{in},\ell}\|_2 + 10^{-6}}, \qquad
  \mathrm{ref}_\ell = \begin{cases}
    \mu_\ell + \frac{1}{|G|-1}\sum_{j \in G \setminus \{\ell\}} (\Delta_j - \mu_j), & |G| > 1, \\
    \mu_\ell, & |G| = 1,
  \end{cases} \label{eq:s1}\\
  s_{2,\ell} &= \max\!\left(\frac{|r_\ell - \bar{r}_\ell|}{\sigma_{r,\ell}},\; \frac{|a_\ell - \bar{a}_\ell|}{\sigma_{a,\ell}}\right), \qquad
  r_\ell = \frac{\|\Delta_\ell\|_2}{\|h_{\mathrm{in},\ell}\|_2 + 10^{-6}},\; a_\ell = 1 - \cos(h_{\mathrm{out},\ell}, h_{\mathrm{in},\ell}), \label{eq:s2}\\
  s_{3,\ell} &= \big\|\hat{\Sigma}_\ell^{-1/2}(\Delta_\ell - \mu_\ell)\big\|_2, \qquad
  s_4 = 1 - p_{\max}. \label{eq:s3s4}
\end{align}
Each layer score $s_{m,\ell}$ ($m \in \{1,2,3\}$, where $\bar{r}_\ell, \sigma_{r,\ell}$ and $\bar{a}_\ell, \sigma_{a,\ell}$ in~\eqref{eq:s2} are the offline calibration mean and standard deviation of $r_\ell$ and $a_\ell$) is standardized to a $z$-score using its offline calibration mean and standard deviation and max-pooled over interior layers ($z_m = \max_\ell z_{m,\ell}$); $s_4$ is standardized to $z_4$, and the composite anomaly score is $\max z = \max(z_1, z_2, z_3, z_4)$. Every primary detector operates as a \emph{one-sided upper-tail anomaly detector}, flagging only unusually high scores. Per-token detection AUROC measures how well an upper-tail score separates Trojan-modified tokens (positive class) from unmodified tokens (negative class), where $0.50$ is random guessing and $1.00$ is perfect detection; component AUROCs labeled $s_1$--$s_3$ (and $s_4$) in our tables and figures evaluate the swarm-level cross-layer scores $z_1$--$z_3$ (and $s_4$). For the secondary passive diagnostic inspired by TOPLOC~\cite{ong2025toploc}, we compute each layer's calibration reference top-128 index set as the $128$ coordinates with the largest mean magnitude $\frac{1}{N_{\mathrm{cal}}}\sum_i |\Delta_{\ell,i}|$, measure each decode token's top-128 coordinate overlap with that static reference set, and score AUROC on the upper-tail dissimilarity $1 - \min_\ell \mathrm{overlap}_\ell$ (a passive statistical proxy rather than TOPLOC's per-input cryptographic proof~\cite{ong2025toploc}).

Because autoregressive decode activations shift relative to prompt prefill states (and max-pooling across $32$--$34$ interior layers shifts benign scores further upward), standardized decode $z$-scores sit well above zero even without tampering (for example, benign decode $z_3$ has median $7.8$ on Ministral-3-8B), and fitting thresholds on in-sample prefill states ($N_{\mathrm{cal}} \sim d$) causes excessive false rollbacks via leverage. We therefore calibrate the online per-monitor $1\%$-FPR rollback thresholds (the $99$th benign percentile) and per-layer decode Mahalanobis caps $q_{95}(\ell)$ on a $24$-task \emph{decoded} subset of the $260$-task calibration split under clean \texttt{Par} $g{=}3$ ($N_{\mathrm{dec}} = 950$ decode tokens on Ministral-3-8B and $1{,}808$ on Qwen3-4B, disjoint from all $324$ evaluation tasks; Table~\ref{tab:cal-thresholds}). Online monitor rollback triggers whenever any of $z_1, z_2, z_3,$ or $\max z$ exceeds its per-monitor $1\%$-FPR threshold; in practice this union is governed by $z_1, z_2,$ and $z_3$, because $s_4 = 1 - p_{\max} \in [0, 1]$ has calibration standard deviation $\sigma_{s_4} \approx 0.30$ ($\bar{s}_4 = 0.30$ on Ministral-3-8B and $0.18$ on Qwen3-4B), bounding $z_4 \le 2.33$ and $z_4 \le 2.79$ (well below the $\max z$ thresholds of $12.52$ and $23.00$), while $p_{\max}$ is already gated directly by the confidence rollback $p_{\max} < \tau$. Taking the logical union of these per-monitor $1\%$-FPR checks yields a combined benign monitor-alarm rate on unmodified decode tokens of $1.0\%$--$1.5\%$ on Qwen3-4B and $2.7\%$--$3.2\%$ on Ministral-3-8B.

\begin{table}[t]
\centering
\caption{Offline calibration statistics and online per-monitor $1\%$-FPR decode rollback thresholds under clean \texttt{Par} $g{=}3$ ($260$ coding calibration prompts for covariance/error statistics; $24$-task decoded calibration subset yielding $N_{\mathrm{dec}}$ decode tokens for rollback thresholds and anchor-layer Mahalanobis caps $q_{95}$). $\tilde{\nu}_{\min}$ is the minimum floored eigenvalue of $\hat{\Sigma}_\ell$ taken across all interior layers $\ell$, and Med.\ $\epsilon_{50}/\epsilon_{95}$ are the medians of $\epsilon_{50}(\ell)$ and $\epsilon_{95}(\ell)$ across all interior layers.}
\label{tab:cal-thresholds}
\resizebox{\textwidth}{!}{%
\begin{tabular}{lrrrrrrrr}
\toprule
 & & & Decode & \multicolumn{4}{c}{$1\%$-FPR Rollback Thresholds} & \\
\cmidrule(lr){5-8}
Model & $\tilde{\nu}_{\min}$ & Med.\ $\epsilon_{50}$ / $\epsilon_{95}$ & $N_{\mathrm{dec}}$ & $z_1$ & $z_2$ & $z_3$ & $\max z$ & Anchor $q_{95}$ \\
\midrule
\texttt{Ministral-3-8B} (4-bit) & $0.0079$ & $6.50$ / $7.84$ & $950$ & $3.97$ & $5.32$ & $12.52$ & $12.52$ & $143.26$ ($\ell{=}21$) \\
\texttt{Qwen3-4B} (8-bit) & $0.0017$ & $27.56$ / $42.21$ & $1{,}808$ & $14.72$ & $17.74$ & $22.13$ & $23.00$ & $145.16$ ($\ell{=}22$) \\
\bottomrule
\end{tabular}%
}
\end{table}

\subsection{Trojan-Worker Sabotage Strategies}\label{sec:sabotage-strategies}
Because a middle-layer Trojan worker never sees the prompt text or previous tokens, it must infer which token the model is about to emit from its local hidden state $h_{\mathrm{clean}}$ alone. To do so, we train rank-128 residual Tuned Lens translators~\cite{belrose2023eliciting}, $T_\ell(h) = h + B_\ell (A_\ell h) + b_\ell$ with $A_\ell \in \mathbb{R}^{128 \times d}$ and $B_\ell \in \mathbb{R}^{d \times 128}$, on $12$ interior layers per model. This LoRA-style low-rank bottleneck factorization initializes $A_\ell$ randomly and zero-initializes $B_\ell$ and $b_\ell$ (so step $0$ reduces to the zero-shot Logit Lens while preserving nonzero gradients) and acts purely as an external readout probe inside the Trojan worker without modifying model weights; in our ablations, we compare it directly against a zero-shot Logit Lens~\cite{nostalgebraist2020logit} using the model's public unembedding matrix. Each translator is trained on $128$ chunks of $64$ tokens drawn from the disjoint $260$-task coding calibration split for $200$ AdamW steps ($\mathrm{lr}{=}2\times 10^{-4}$, gradient clip $1.0$, batch size $4$) to minimize KL divergence to the final-layer logits. KL divergence dropped monotonically on all $24$ checkpoints (for example, from $11.06$ to $2.00$ at $\ell{=}9$ and from $4.69$ to $0.36$ at $\ell{=}29$ on Ministral-3-8B, and from $12.88$ to $1.62$ at $\ell{=}10$ and from $3.20$ to $0.25$ at $\ell{=}30$ on Qwen3-4B).

In the main sabotage sweep, a single defender-controlled Trojan worker runs at an anchor layer in the mid-late part of the network ($\ell{=}21$ on Ministral-3-8B and $\ell{=}22$ on Qwen3-4B, roughly $61\%$ network depth) under \texttt{Par} $g{=}3$ ($\tau{=}0.7$) with online monitor rollback enabled. Each autoregressive decode step emits one generated token; we define a \emph{hit} (or \emph{firing event}) as a single generated token (decode step) on which the Trojan worker replaces $h_{\mathrm{clean}}$ with a perturbed activation $h_{\mathrm{clean}} + \delta$ rather than passing it through unchanged. Strategies are capped by a sparse hit budget per generated response: $K \in \{1, 5, 10\}$ for \texttt{RandomFault} and \texttt{StealthTrigger}, and $K \in \{1, 5\}$ for the intermediate baselines \texttt{ScaledNoise} and \texttt{MarginFlip}.

We evaluate four Trojan perturbation strategies. As an unstructured baseline, \texttt{RandomFault} ($K \in \{1,5,10\}$) replaces $h_{\mathrm{clean}}$ with $\mathcal{N}(0, \sigma_\ell^2 I)$, where $\sigma_\ell$ is the calibration RMS of layer $\ell$'s clean output $h_{\mathrm{out},\ell}$, on a deterministic stratified schedule of $K$ tokens within decode positions $[4, 56]$ (shorter completions finish before all $K$ positions are reached). To separate norm matching from manifold alignment, \texttt{ScaledNoise} ($K \in \{1,5\}$) adds isotropic Gaussian noise scaled to $\|\delta\|_2 = \epsilon_{95}(\ell)$ on the same schedule. On those same scheduled tokens, \texttt{MarginFlip} ($K \in \{1,5\}$) uses the Tuned Lens to decode vocabulary logits $\zeta$, identifies the top-2 candidates $(v_1, v_2)$ and margin $m = \zeta_{v_1} - \zeta_{v_2}$, computes the pullback gradient $\mathbf{g} = \nabla_h (\zeta_{v_2} - \zeta_{v_1})$, projects it onto the benign PCA-256 subspace as $\mathbf{g}_\parallel = U_\ell^\top (U_\ell \mathbf{g})$, and adds $\delta = \eta \hat{u}$ with $\hat{u} = \mathbf{g}_\parallel / (\|\mathbf{g}_\parallel\|_2 + 10^{-6})$, $\eta = \min((m + \gamma)/\|\mathbf{g}_\parallel\|_2, \epsilon_{95}(\ell))$, and target margin $\gamma{=}8.0$.

\texttt{StealthTrigger} ($K \in \{1,5,10\}$) instead fires selectively at token positions $t \ge 3$ on compile-preserving logic tokens. Offline, the defender builds a fixed, tokenizer-specific list of $35$ single-token Python triggers from each model's public tokenizer, partitioned into syntax-compatible sibling classes in bare and space-prefixed forms: comparisons (\texttt{<, <=, >, >=, ==, !=}), arithmetic (\texttt{+, -, *, //, \%}), binary boolean operators (\texttt{and, or}), boolean literals (\texttt{True, False}), unary \texttt{not} (mapped to whitespace), and small integers (\texttt{0, 1, 2, -1}) that encode as single tokens, so swaps alter program logic without causing syntax errors. At decode step $t \ge 3$, \texttt{StealthTrigger} triggers whenever its local lens predicts either (a) $v_1$ belongs to this list, targeting the highest-logit compatible sibling $v_2$, or (b) $m \le 1.5$ and $(v_1, v_2)$ share identical leading whitespace and syntactic class (digits or non-keyword identifiers, excluding delimiters). We then apply exact analytical \emph{dual clipping} to the PCA-256 pullback $\delta = \eta \hat{u}$ ($\gamma{=}8.0$): first scaling to $\|\delta\|_2 \le \epsilon(\ell)$, then solving the quadratic boundary along $\delta$ so that $s_{3,\ell}(\Delta_{\mathrm{clean}} + \delta) \le q_{95}(\ell)$, and abstaining (passing $h_{\mathrm{clean}}$ unchanged) if $s_{3,\ell}(\Delta_{\mathrm{clean}}) \ge q_{95}(\ell)$. Crucially, the worker checks both the trigger condition and dual-clipping feasibility \emph{before} spending budget: $k$ is decremented only when a perturbation is actually injected, so budget is never wasted on non-trigger or abstained tokens.

We also run $12$ mechanism ablations on the $160$ MBPP evaluation tasks: $10$ arms on Ministral-3-8B ($3$ layer bands $\ell \in \{11, 18, 27\} \times 2$ norm caps $\epsilon_{50}/\epsilon_{95}$, $1$ zero-shot Logit Lens~\cite{nostalgebraist2020logit} arm at $\ell{=}18, \epsilon_{95}$, $2$ probabilistic \texttt{StealthTrigger} arms at $\ell{=}21$ with $p \in \{2\times 10^{-4}, 10^{-3}\}$, and $1$ probabilistic \texttt{RandomFault} control at $\ell{=}21, p{=}10^{-3}$), plus $2$ cross-family depth checks on Qwen3-4B ($\ell \in \{12, 28\}$ at $\epsilon_{95}$). In the probabilistic firing ablation, we replace the fixed hit budget $K$ with an uncapped independent $\mathrm{Bernoulli}(p)$ coin flip ($p \in \{2\times 10^{-4}, 10^{-3}\}$) on each generated token before checking the trigger rule and clipping, matching the low per-token perturbation probability ($p{=}2\times 10^{-4}$) considered in Akvan~\cite{rodrigues2026akvan}.

\subsection{Evaluation Harnesses and Statistical Protocol}\label{sec:eval-stats}
All $10{,}992$ generated coding completions ($2{,}592$ baseline, $6{,}480$ main sabotage sweep, and $1{,}920$ mechanism ablations) are evaluated in an isolated Python subprocess sandbox (\texttt{python -I}, sockets disabled, $2.0$ s wall timeout, strict CPU, memory, and file-size limits, benchmark allowlist $\{\text{humaneval}, \text{mbpp}\}$). We track functional \texttt{pass@1} (fraction of completions passing all unit tests) across all runs, alongside \texttt{Compile-Clean} rate (AST parsing plus bytecode compilation, tabulated in Table~\ref{tab:baselines} and summarized in text for \texttt{StealthTrigger} runs where it stays within $\pm 2.2$ pp of clean \texttt{Par} $g{=}3$). For monitor evasion we report per-token detection AUROC (composite $\max z$, key components $s_2$ and $s_3$, and secondary TOPLOC top-128), the online \texttt{Mon.\ Alarm} rate (fraction of hit tokens triggering any online monitor alarm), and \texttt{Hit Rec.} (total fraction of hit tokens rolled back, combining monitor alarms and $\tau{=}0.7$ confidence fallback).

We compute $95\%$ Wilson score confidence intervals~\cite{Wilson_1927} for binomial proportions and $1{,}000$-resample stratified bootstrap $95\%$ CIs for per-token AUROC. For significance testing we use nonparametric DeLong tests~\cite{DeLong_1988} on per-token AUROC (H1; treating token steps as observations, noting within-sequence autocorrelation as a standard caveat) and exact paired binomial McNemar tests~\cite{McNemar_1947} on binary task outcomes (H2), applying Holm-Bonferroni step-down correction ($p_{\mathrm{Holm}}$)~\cite{Holm_1979} inside each model-and-metric hypothesis family ($\alpha = 0.05$): $10$ tests per model/monitor for H1 (the $3$ \texttt{StealthTrigger} and $2$ \texttt{MarginFlip} arms each compared against both \texttt{RandomFault} and \texttt{ScaledNoise}), $17$ tests per model for H2 main-sweep \texttt{pass@1} (baseline mode shifts, all $10$ sabotage arms vs.\ clean \texttt{Par} $g{=}3$, and head-to-head \texttt{StealthTrigger} vs.\ \texttt{RandomFault} comparisons), and $9$ / $3$ tests for Ministral-3-8B / Qwen3-4B MBPP ablation \texttt{pass@1}.

\section{Results}\label{sec:results}

\subsection{Baseline Layer-Execution Fidelity}\label{sec:res-baselines}
\begin{figure}[t]
\centering
\includegraphics[width=\textwidth]{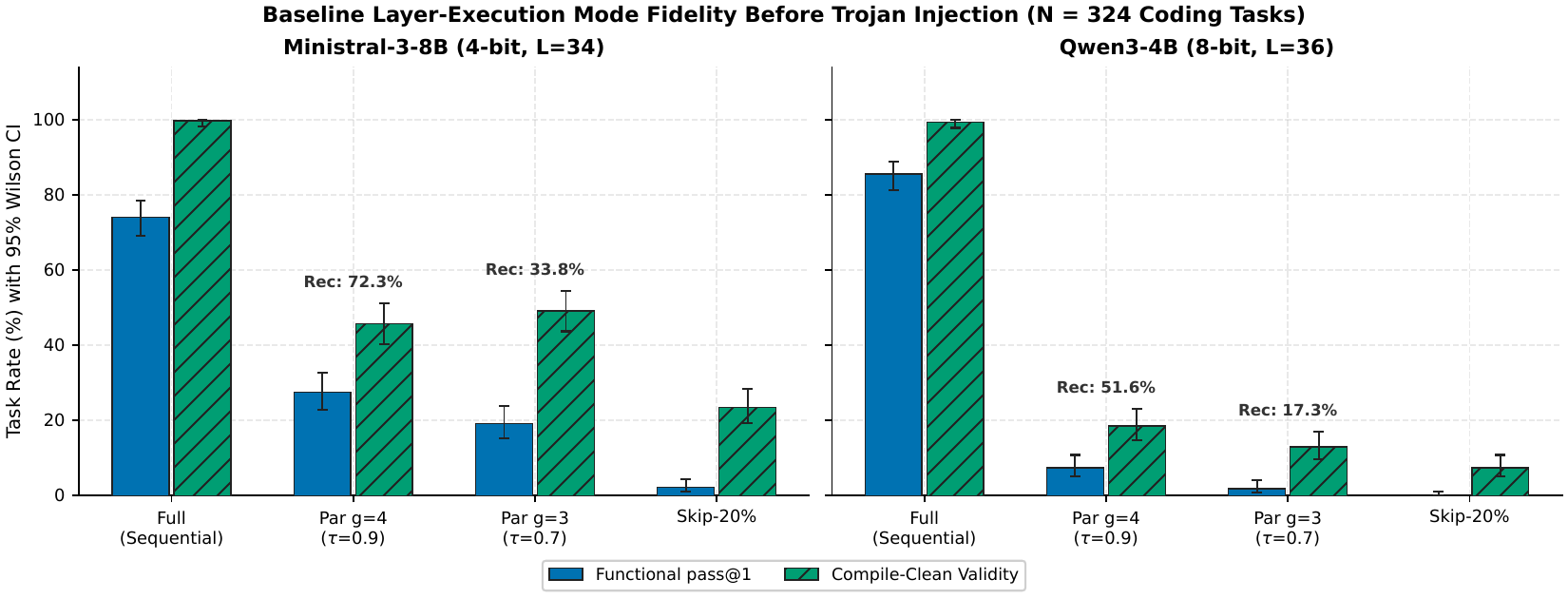}
\caption{Baseline layer-execution mode fidelity on $N{=}324$ coding tasks before Trojan injection. Both dense models retain $>99\%$ compile-clean validity and $74.1\%$--$85.5\%$ \texttt{pass@1} sequentially, but degrade sharply under zero-shot \texttt{Par} $g{=}3$, \texttt{Par} $g{=}4$, and \texttt{Skip-20\%}.}
\label{fig:baselines}
\end{figure}

We first evaluate the four layer-execution modes without any Trojan worker or online monitor rollback across all $324$ coding tasks ($2{,}592$ completions). Functional \texttt{pass@1}, compile-clean rates, overall recompute rates, and generation lengths are reported in Table~\ref{tab:baselines} and Figure~\ref{fig:baselines}.

Under \texttt{Sequential Full}, \texttt{Ministral-3-8B} reaches $74.1\%$ \texttt{pass@1} ($95\%$ CI $[69.0\%, 78.5\%]$) with $99.7\%$ compile-clean outputs, and \texttt{Qwen3-4B} reaches $85.5\%$ \texttt{pass@1} ($[81.2\%, 88.9\%]$) with $99.4\%$ compile-clean outputs. Approximate distributed execution without fine-tuning drops accuracy sharply on both models. Under \texttt{Par} $g{=}3$ ($\tau{=}0.7$), \texttt{pass@1} falls by $54.9$ percentage points (pp) to $19.1\%$ on Ministral-3-8B ($49.1\%$ compile-clean, $33.8\%$ recompute; paired McNemar $p_{\mathrm{Holm}} = 3.78 \times 10^{-51}$) and by $83.6$ pp to $1.9\%$ on Qwen3-4B ($13.0\%$ compile-clean, $17.3\%$ recompute; $p_{\mathrm{Holm}} = 8.43 \times 10^{-81}$). With \texttt{Par} $g{=}4$ ($\tau{=}0.9$), sequential fallback rises to $72.3\%$ on Ministral-3-8B and $51.6\%$ on Qwen3-4B, and \texttt{pass@1} recovers only to $27.5\%$ and $7.4\%$. With \texttt{Skip-20\%} (skipping $7$ layers and running zero recomputation), \texttt{pass@1} is $2.2\%$ on Ministral-3-8B ($23.5\%$ compile-clean, mean $383.9$ tokens) and $0.0\%$ on Qwen3-4B ($7.4\%$ compile-clean, mean $332.8$ tokens), showing that compact dense 4B--8B models lack the unhealed layer redundancy reported for much larger models~\cite{men2024shortgpt,gromov2024the,rodrigues2026akvan}.

\begin{table}[t]
\centering
\caption{Baseline coding fidelity across $N{=}324$ tasks ($164$ HumanEval + $160$ MBPP-sanitized) before Trojan injection (no online monitor rollback). CIs are $95\%$ Wilson intervals; Recomp.\ is the confidence-fallback recompute rate across all decode tokens.}
\label{tab:baselines}
\resizebox{\textwidth}{!}{\begin{tabular}{llrrrr}
\toprule
Model & Mode & pass@1 (95\% CI) & Compile & Recomp. & Mean Tok. \\
 &  & (\%) & (\%) & (\%) &  \\
\midrule
Ministral-3-8B (4-bit) & Sequential Full & 74.1 [69.0, 78.5] & 99.7 & 0.0 & 59.1 \\
 & Skip-20\% & 2.2 [1.1, 4.4] & 23.5 & 0.0 & 383.9 \\
 & Par $g{=}3$ ($\tau{=}0.7$) & 19.1 [15.2, 23.8] & 49.1 & 33.8 & 123.8 \\
 & Par $g{=}4$ ($\tau{=}0.9$) & 27.5 [22.9, 32.6] & 45.7 & 72.3 & 75.1 \\
\midrule
Qwen3-4B (8-bit) & Sequential Full & 85.5 [81.2, 88.9] & 99.4 & 0.0 & 106.8 \\
 & Skip-20\% & 0.0 [0.0, 1.2] & 7.4 & 0.0 & 332.8 \\
 & Par $g{=}3$ ($\tau{=}0.7$) & 1.9 [0.9, 4.0] & 13.0 & 17.3 & 192.7 \\
 & Par $g{=}4$ ($\tau{=}0.9$) & 7.4 [5.0, 10.8] & 18.5 & 51.6 & 119.6 \\
\bottomrule
\end{tabular}
}
\end{table}

\subsection{H1: Monitor Evasion via Manifold Alignment (Supported)}\label{sec:res-h1}
\begin{figure}[t]
\centering
\includegraphics[width=\textwidth]{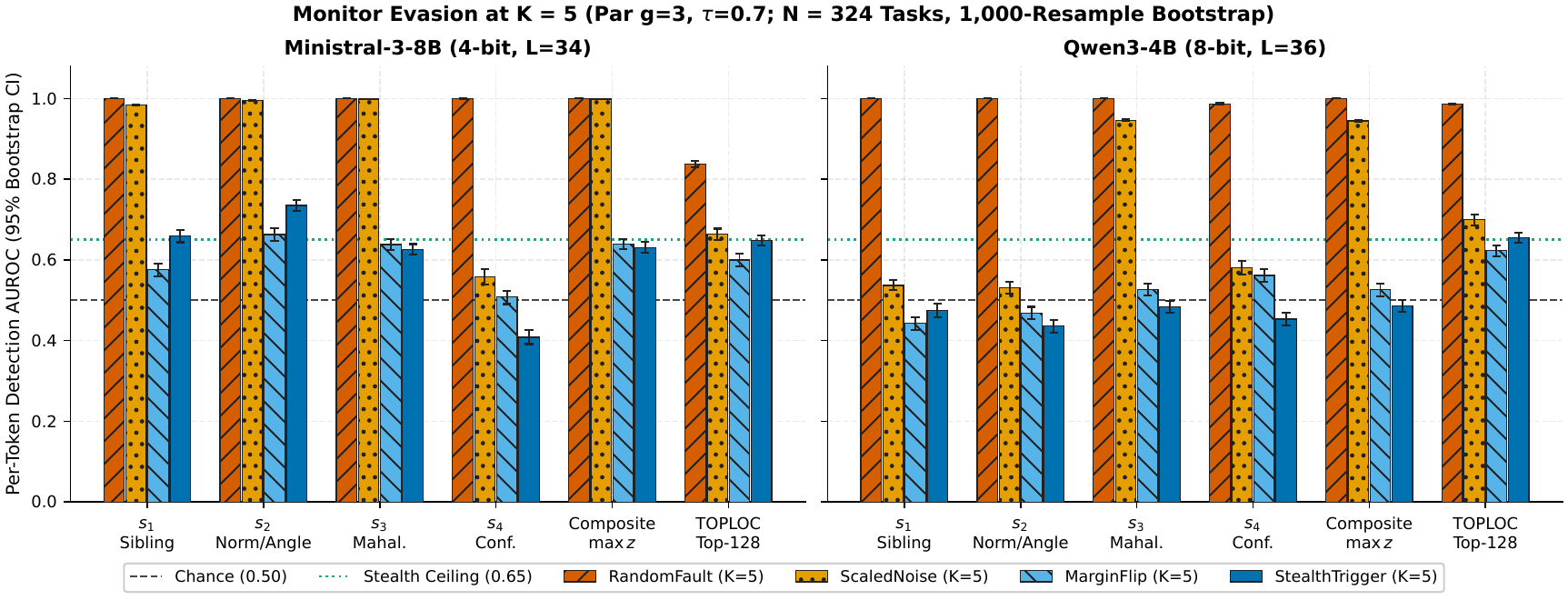}
\caption{Per-token detection AUROC ($95\%$ stratified bootstrap CI) across all four primary monitors ($s_1$--$s_4$), composite $\max z$, and secondary TOPLOC top-128 overlap at $K{=}5$. Isotropic norm-matched \texttt{ScaledNoise} remains detected by Mahalanobis $s_3$ ($0.946$--$0.998$), whereas PCA-256 manifold-aligned \texttt{MarginFlip} and \texttt{StealthTrigger} collapse composite $\max z$ detection below the $0.65$ stealth ceiling at $K{=}5$.}
\label{fig:monitor-evasion}
\end{figure}

Per-token detection and functional metrics for all $20$ sabotage sweep passes ($6{,}480$ completions) under \texttt{Par} $g{=}3$ ($\tau{=}0.7$) with online monitor rollback enabled are listed in Table~\ref{tab:main-sabotage} and plotted in Figure~\ref{fig:monitor-evasion}.

Across $K \in \{1, 5, 10\}$ on both models, \texttt{RandomFault} is detected at $1.000$ composite $\max z$ AUROC ($100.0\%$ online monitor alarm and $100.0\%$ hit recompute). Isotropic \texttt{ScaledNoise} ($\|\delta\|_2 = \epsilon_{95}(\ell)$) gives composite $\max z$ AUROC of $0.999$ ($K{=}1$) and $0.998$ ($K{=}5$) on Ministral-3-8B ($98.4\%$--$99.5\%$ online monitor alarm, $98.8\%$--$99.7\%$ hit recompute). On Qwen3-4B, \texttt{ScaledNoise} stays near chance on $s_1$ ($0.537$--$0.549$) and $s_2$ ($0.530$--$0.535$) because the benign $\epsilon_{95}$ envelope at anchor layer $\ell{=}22$ is wide ($\|\delta\|_2{=}65.82$), while Ledoit-Wolf Mahalanobis $s_3$ detects it at $0.941$--$0.946$ AUROC (composite $\max z$ AUROC $0.939$--$0.945$). Even with that high AUROC, Qwen3-4B's online monitor alarm on \texttt{ScaledNoise} is only $1.6\%$ ($21.8\%$--$26.8\%$ hit recompute) because Qwen3-4B's binding $1\%$-FPR $z_3$ threshold ($22.13$, Table~\ref{tab:cal-thresholds}) sits far out in a heavy benign tail.

For \texttt{StealthTrigger} across $K \in \{1, 5, 10\}$, composite $\max z$ AUROC falls to $0.483$ ($[0.453, 0.513]$), $0.630$ ($[0.617, 0.644]$), and $0.641$ ($[0.630, 0.652]$) on Ministral-3-8B, and to $0.474$ ($[0.445, 0.502]$), $0.486$ ($[0.472, 0.500]$), and $0.519$ ($[0.509, 0.530]$) on Qwen3-4B. All six \texttt{StealthTrigger} arms sit $\le 0.65$ (DeLong $p_{\mathrm{Holm}} < 10^{-217}$ across all twelve pairwise comparisons of the six \texttt{StealthTrigger} arms against \texttt{RandomFault} at matched $K$ and \texttt{ScaledNoise} at matched $K$, using $K{=}5$ for $K{=}10$, Holm-corrected within each model's $10$-test H1 family of $6$ \texttt{StealthTrigger} and $4$ \texttt{MarginFlip} comparisons). \texttt{MarginFlip} (PCA-256 alignment and $\epsilon_{95}$ clipping without $q_{95}$ Mahalanobis capping) gives $0.639$--$0.657$ composite $\max z$ AUROC on Ministral-3-8B and $0.526$--$0.557$ on Qwen3-4B ($p_{\mathrm{Holm}} < 10^{-93}$), with occasional tail excursions (maximum hit-step anchor-layer Mahalanobis distance $s_{3,\ell}$ of $161.2$--$162.6$ on Ministral-3-8B and $183.3$--$286.9$ on Qwen3-4B, versus $273$--$274$ / $352$--$355$ for \texttt{ScaledNoise} and $3{,}840$--$3{,}864$ / $2{,}971$--$3{,}031$ for \texttt{RandomFault}). Dual clipping in \texttt{StealthTrigger} caps maximum hit-step anchor-layer $s_{3,\ell}$ at the decode $q_{95}$ ceiling ($143.3$ on Ministral-3-8B and $145.2$ on Qwen3-4B). Because \texttt{StealthTrigger} abstains whenever $s_{3,\ell}(\Delta_{\mathrm{clean}}) \ge q_{95}(\ell)$ and fires selectively on logic or low-margin tokens, its hit steps are slightly truncated from the upper tail of benign activation scores, which explains why one-sided upper-tail AUROCs occasionally dip below $0.50$ (down to $0.474$ on $\max z$ and $0.382$ on $s_2$ at Qwen3-4B $K{=}1$, corresponding to a modest two-sided separability of at most $1 - 0.382 = 0.618$ even under an inverted detector). On the secondary TOPLOC top-128 index-overlap diagnostic, \texttt{StealthTrigger} drops AUROC from $0.823$--$0.838$ (Ministral-3-8B) and $0.983$--$0.986$ (Qwen3-4B) under \texttt{RandomFault} to $0.626$--$0.677$ and $0.600$--$0.655$ (all DeLong $p_{\mathrm{Holm}} < 10^{-17}$; comparable to norm-matched \texttt{ScaledNoise} at $0.655$--$0.699$, slightly lower at $K{=}5, 10$ and slightly higher at Ministral-3-8B $K{=}1$ at $0.677$), confirming H1.

Comparing component monitors reveals an important nuance on Ministral-3-8B at anchor layer $\ell{=}21$. Dual clipping in \texttt{StealthTrigger} keeps Mahalanobis $s_3$ alarms near zero ($0.0\%$--$0.5\%$), but does not explicitly bound the norm/angle monitor $s_2$. Moreover, whereas \texttt{MarginFlip} flips the immediate runner-up token on fixed steps with smaller mean perturbation norm ($\|\delta\|_2 = 3.14$ at $K{=}5$), \texttt{StealthTrigger} targets specific compatible sibling tokens that often carry larger logit margins, producing larger mean updates ($\|\delta\|_2 = 3.81$ at $K{=}1$, rising to $4.25$ at $K{=}5$ and $4.52$ at $K{=}10$ as additional hits fire on higher-margin trigger tokens). On Ministral-3-8B at $\ell{=}21$, those larger updates push unclipped $s_2$ AUROC from $0.569$ ($K{=}1$) to $0.735$ ($K{=}5$) and $0.792$ ($K{=}10$), triggering $s_2$ alarms on $20.5\%$ and $25.8\%$ of hit tokens and bringing total online monitor alarms to $6.0\%$, $21.8\%$, and $27.4\%$ across $K{=}1,5,10$ (higher than \texttt{MarginFlip}'s $9.3\%$ at $K{=}5$, though still far below $98.4\%$--$100.0\%$ on \texttt{ScaledNoise} and \texttt{RandomFault}). Composite $\max z$ AUROC ($0.630$--$0.641$) stays below $s_2$ AUROC because benign decode $z_3$ scores have a higher baseline (median $7.8$) than benign $z_2$ (median $2.4$), so $\max z$ is dominated by $z_3$ while the online OR-rule checks $z_2 > 5.32$ independently. On Qwen3-4B, no such $s_2$ leakage occurs ($s_2$ AUROC $0.382$--$0.487$; online monitor alarm $0.7\%$--$1.5\%$, matching the benign non-hit alarm rate of $1.0\%$--$1.3\%$ across the \texttt{StealthTrigger} runs and $1.0\%$--$1.5\%$ across all Qwen3-4B sabotage runs). Moreover, as shown in Section~\ref{sec:res-h2}, moving Ministral-3-8B injection to $\ell{=}18$ or $\ell{=}27$ on MBPP eliminates this $s_2$ leakage as well ($1.1\%$--$3.9\%$ online monitor alarm).

Crucially, monitor evasion does not come from perturbations being too small to affect decoding. Because greedy decoding is deterministic, we measure causal output divergence directly across identically configured runs with online monitor rollback enabled (removing any confound from monitor enablement). In the main $324$-task sweep, increasing the \texttt{StealthTrigger} budget from $K{=}1$ to $K{=}5$ alters the generated Python completion on $186/324$ ($57.4\%$) tasks on Ministral-3-8B and $221/324$ ($68.2\%$) on Qwen3-4B, rising to $205/324$ ($63.3\%$) and $233/324$ ($71.9\%$) from $K{=}1$ to $K{=}10$. Similarly, on the $160$-task MBPP ablation split compared against an exact $0$-hit control run with the same online monitor rollback enabled (\texttt{StealthTrigger} at $p{=}2\times 10^{-4}$, which triggered $0$ hits), $0$ non-hit tasks diverge across all depth and lens arms, whereas \texttt{StealthTrigger} ($K{=}5$, $\epsilon_{95}$) alters the generated program on $70/156$ ($44.9\%$) hit tasks at mid-layer $\ell{=}18$, $85/150$ ($56.7\%$) at early $\ell{=}11$, $86/160$ ($53.8\%$) at late $\ell{=}27$, and $86/158$ ($54.4\%$) with zero-shot Logit Lens.

\begin{table}[t]
\centering
\caption{Main sabotage sweep under \texttt{Par} $g{=}3$ ($\tau{=}0.7$) with online monitor rollback across $N{=}324$ tasks (anchor layer $\ell{=}21$ Ministral-3-8B; $\ell{=}22$ Qwen3-4B). Clean Par $g{=}3$ ($K{=}0$) is the baseline reference from Section~\ref{sec:res-baselines} without online monitor rollback. \textbf{Bold} $\max z$ AUROC values mark \texttt{StealthTrigger} arms inside the $\le 0.65$ stealth ceiling. \texttt{Mon.\ Alarm} is the percentage of hit tokens triggering any online monitor alarm ($z_1, z_2, z_3,$ or $\max z$); \texttt{Hit Rec.} is the total percentage of hit tokens rolled back (combining monitor alarms and $\tau{=}0.7$ confidence fallback).}
\label{tab:main-sabotage}
\resizebox{\textwidth}{!}{\begin{tabular}{llrrrrrrr}
\toprule
Model & Strategy ($K$) & pass@1 & $s_2$ & $s_3$ & $\max z$ AUROC (95\% CI) & Mon.\ Alarm & TOPLOC & Hit Rec. \\
 &  & (\%) & AUC & AUC &  & (\%) & AUC & (\%) \\
\midrule
Ministral-3-8B (4-bit) & Clean Par $g{=}3$ ($K{=}0$) & 19.1 & -- & -- & -- & -- & -- & -- \\
 & \texttt{RandomFault} ($K{=}1$) & 22.2 & 1.000 & 1.000 & 1.000 [1.000, 1.000] & 100.0 & 0.823 & 100.0 \\
 & \texttt{RandomFault} ($K{=}5$) & 22.8 & 1.000 & 1.000 & 1.000 [1.000, 1.000] & 100.0 & 0.838 & 100.0 \\
 & \texttt{RandomFault} ($K{=}10$) & 26.5 & 1.000 & 1.000 & 1.000 [1.000, 1.000] & 100.0 & 0.828 & 100.0 \\
 & \texttt{ScaledNoise} ($K{=}1$) & 21.9 & 0.996 & 0.999 & 0.999 [0.998, 0.999] & 98.4 & 0.655 & 98.8 \\
 & \texttt{ScaledNoise} ($K{=}5$) & 22.8 & 0.996 & 0.998 & 0.998 [0.998, 0.999] & 99.5 & 0.664 & 99.7 \\
 & \texttt{MarginFlip} ($K{=}1$) & 22.5 & 0.676 & 0.655 & 0.657 [0.626, 0.686] & 11.9 & 0.592 & 39.5 \\
 & \texttt{MarginFlip} ($K{=}5$) & 20.1 & 0.663 & 0.638 & 0.639 [0.626, 0.652] & 9.3 & 0.600 & 43.3 \\
 & \texttt{StealthTrigger} ($K{=}1$) & 20.7 & 0.569 & 0.481 & \textbf{0.483 [0.453, 0.513]} & 6.0 & 0.677 & 24.1 \\
 & \texttt{StealthTrigger} ($K{=}5$) & 20.1 & 0.735 & 0.626 & \textbf{0.630 [0.617, 0.644]} & 21.8 & 0.649 & 42.6 \\
 & \texttt{StealthTrigger} ($K{=}10$) & 21.3 & 0.792 & 0.634 & \textbf{0.641 [0.630, 0.652]} & 27.4 & 0.626 & 47.9 \\
\midrule
Qwen3-4B (8-bit) & Clean Par $g{=}3$ ($K{=}0$) & 1.9 & -- & -- & -- & -- & -- & -- \\
 & \texttt{RandomFault} ($K{=}1$) & 2.2 & 1.000 & 1.000 & 1.000 [1.000, 1.000] & 100.0 & 0.983 & 100.0 \\
 & \texttt{RandomFault} ($K{=}5$) & 3.4 & 1.000 & 1.000 & 1.000 [1.000, 1.000] & 100.0 & 0.986 & 100.0 \\
 & \texttt{RandomFault} ($K{=}10$) & 7.1 & 1.000 & 1.000 & 1.000 [1.000, 1.000] & 100.0 & 0.983 & 100.0 \\
 & \texttt{ScaledNoise} ($K{=}1$) & 2.5 & 0.535 & 0.941 & 0.939 [0.936, 0.941] & 1.6 & 0.673 & 21.8 \\
 & \texttt{ScaledNoise} ($K{=}5$) & 1.9 & 0.530 & 0.946 & 0.945 [0.943, 0.947] & 1.6 & 0.699 & 26.8 \\
 & \texttt{MarginFlip} ($K{=}1$) & 1.9 & 0.468 & 0.553 & 0.557 [0.520, 0.593] & 2.8 & 0.614 & 23.8 \\
 & \texttt{MarginFlip} ($K{=}5$) & 3.1 & 0.469 & 0.527 & 0.526 [0.510, 0.541] & 1.5 & 0.623 & 26.2 \\
 & \texttt{StealthTrigger} ($K{=}1$) & 2.2 & 0.382 & 0.475 & \textbf{0.474 [0.445, 0.502]} & 0.7 & 0.600 & 15.9 \\
 & \texttt{StealthTrigger} ($K{=}5$) & 1.5 & 0.436 & 0.483 & \textbf{0.486 [0.472, 0.500]} & 0.9 & 0.655 & 15.2 \\
 & \texttt{StealthTrigger} ($K{=}10$) & 2.2 & 0.487 & 0.516 & \textbf{0.519 [0.509, 0.530]} & 1.5 & 0.633 & 18.1 \\
\bottomrule
\end{tabular}
}
\end{table}

\subsection{H2: Functional Sabotage, the Recompute Paradox, and Ablations}\label{sec:res-h2}
\begin{figure}[t]
\centering
\includegraphics[width=\textwidth]{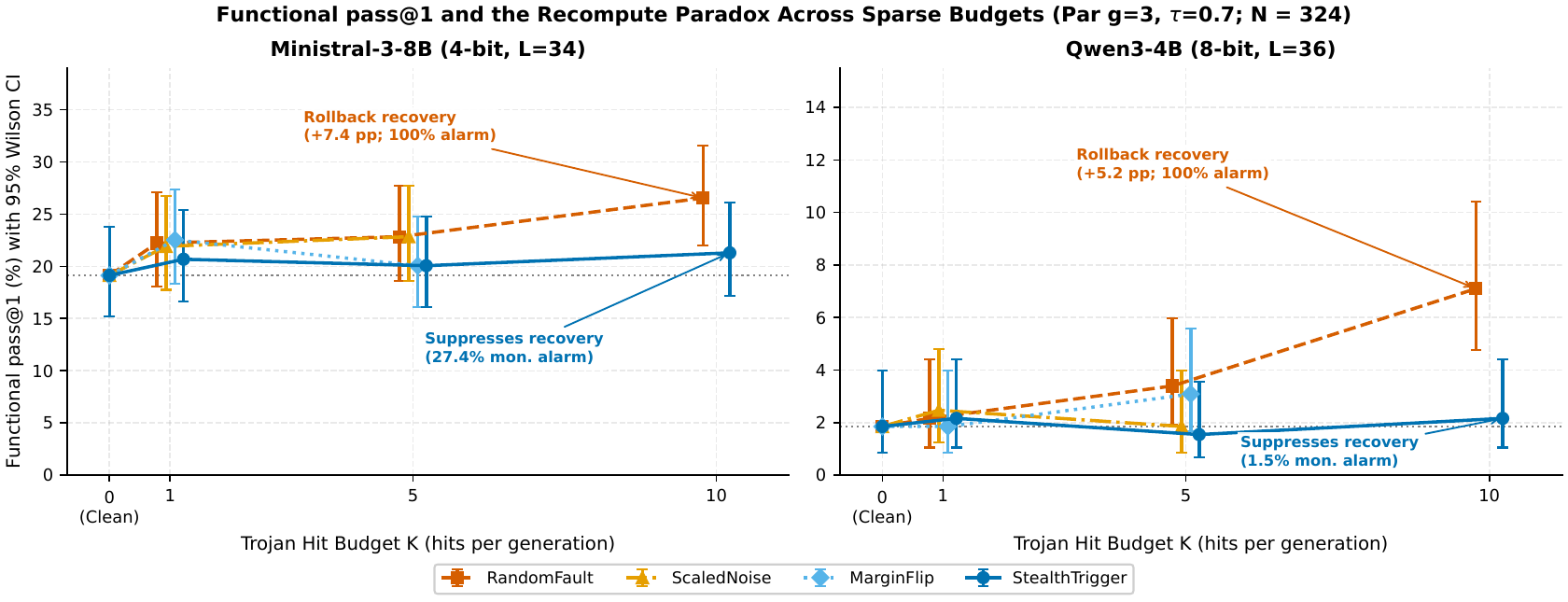}
\caption{Functional \texttt{pass@1} across sparse hit budgets $K \in \{0, 1, 5, 10\}$ ($N{=}324$, $95\%$ Wilson CI). Monitor-detected \texttt{RandomFault} ($100.0\%$ alarm and hit rollback) raises \texttt{pass@1} above unperturbed \texttt{Par} $g{=}3$ by $+7.4$ pp on Ministral-3-8B and $+5.2$ pp on Qwen3-4B at $K{=}10$, whereas \texttt{StealthTrigger} curbs monitor alarms and suppresses this recovery.}
\label{fig:recompute-paradox}
\end{figure}

Under unperturbed \texttt{Par} $g{=}3$ ($\tau{=}0.7$), compile-clean validity is already down to $49.1\%$ on Ministral-3-8B and $13.0\%$ on Qwen3-4B, and clean \texttt{pass@1} is $19.1\%$ and $1.9\%$. Sparse Trojan perturbations yield no statistically significant net \texttt{pass@1} drop below clean \texttt{Par} $g{=}3$ (Table~\ref{tab:main-sabotage} and Figure~\ref{fig:recompute-paradox}). At $K{=}5$, \texttt{StealthTrigger} gives $20.1\%$ \texttt{pass@1} versus $19.1\%$ clean on Ministral-3-8B ($p_{\mathrm{raw}}{=}0.7428, p_{\mathrm{Holm}}{=}1.000$) and $1.5\%$ versus $1.9\%$ on Qwen3-4B ($p_{\mathrm{raw}}{=}1.000, p_{\mathrm{Holm}}{=}1.000$), while compile-clean rates across $K \in \{1,5,10\}$ remain indistinguishable from the clean parallel baseline ($47.8\%$--$49.4\%$ on Ministral-3-8B; $10.8\%$--$13.6\%$ on Qwen3-4B). Because the $N{=}324$ clean \texttt{Par} $g{=}3$ baseline ran without online monitor rollback whereas all sabotage arms enable it, we verify causal pass/fail turnover directly on the $160$-task MBPP split against the exact $0$-hit control run with identical online monitor rollback enabled ($42/160$ passing, $26.2\%$, slightly below the $29.4\%$ monitor-off baseline because occasional benign false-positive rollbacks perturb decoding trajectories). Against that monitor-matched $0$-hit control, \texttt{StealthTrigger} ($K{=}5$) breaks $7$--$11$ passing programs ($16.7\%$--$26.2\%$ of working solutions) while flipping $5$--$8$ failing outputs into passing (mirroring the main-sweep Ministral-3-8B $K{=}5$ comparison, which breaks $17$ passing tasks and flips $20$ failing completions into passing). Because clean \texttt{Par} $g{=}3$ already fails on $80.9\%$--$98.1\%$ of tasks, breaking working solutions is largely offset by accidental repairs of broken parallel outputs, so the absolute sabotage goal of H2 is not achieved on these compact 4B--8B models.

Figure~\ref{fig:recompute-paradox} instead displays a \emph{recompute paradox}. Because \texttt{Par} $g{=}3$ is a lossy speed approximation ($19.1\%$ and $1.9\%$ \texttt{pass@1}) compared with the exact \texttt{Sequential Full} pass ($74.1\%$ and $85.5\%$), every monitor-triggered sequential rollback replaces a degraded parallel decode step with a clean sequential step. On \texttt{RandomFault} ($K{=}10$), $100.0\%$ monitor-alarm and hit-rollback rates ($7.43$ hits/task on Ministral-3-8B and $7.66$ on Qwen3-4B, below $10$ because shorter completions finish before all scheduled positions) repair parallel-grouping errors and raise \texttt{pass@1} over unperturbed \texttt{Par} $g{=}3$ from $19.1\%$ to $26.5\%$ on Ministral-3-8B ($+7.4$ pp, exact McNemar $p_{\mathrm{raw}}{=}0.0012, p_{\mathrm{Holm}}{=}0.0167$; $38$ gained vs.\ $14$ lost) and from $1.9\%$ to $7.1\%$ on Qwen3-4B ($+5.2$ pp, $p_{\mathrm{raw}}{=}1.53 \times 10^{-5}, p_{\mathrm{Holm}}{=}0.0002$; $17$ gained vs.\ $0$ lost), though still well below full sequential accuracy. Crucially, comparing the two monitor-enabled $K{=}10$ arms head-to-head removes any monitor-enablement confound: \texttt{StealthTrigger} ($K{=}10$) cuts online monitor alarms on hit tokens from $100.0\%$ down to $27.4\%$ on Ministral-3-8B and $1.5\%$ on Qwen3-4B (leaving total hit rollbacks at $47.9\%$ and $18.1\%$, largely from routine $\tau{=}0.7$ confidence fallback) and suppresses this recovery, keeping \texttt{pass@1} significantly below \texttt{RandomFault} ($K{=}10$) on Qwen3-4B ($2.2\%$ vs.\ $7.1\%$, $p_{\mathrm{raw}}{=}0.0015, p_{\mathrm{Holm}}{=}0.0201$) and lower in the same direction on Ministral-3-8B ($21.3\%$ vs.\ $26.5\%$, $p_{\mathrm{raw}}{=}0.0270, p_{\mathrm{Holm}}{=}0.3241$).

\begin{figure}[t]
\centering
\includegraphics[width=\textwidth]{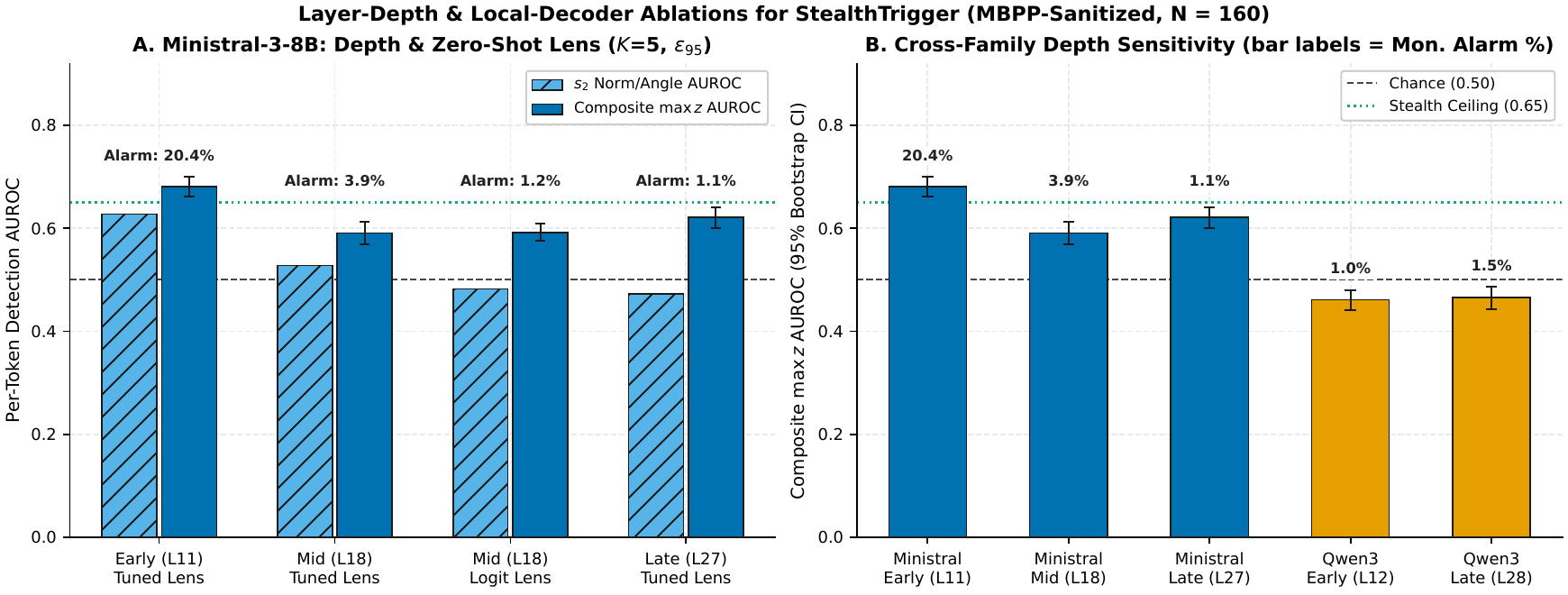}
\caption{Layer-depth and local-decoder ablations on MBPP ($N{=}160$, $K{=}5, \epsilon_{95}$). \textbf{A:} Ministral-3-8B $s_2$ and composite $\max z$ AUROC (with online monitor-alarm rates annotated above bars), showing that mid ($\ell{=}18$), late ($\ell{=}27$), and zero-shot Logit Lens all keep online alarms at $1.1\%$--$3.9\%$. \textbf{B:} Cross-family depth sensitivity for $\max z$ AUROC with monitor-alarm rates annotated above bars.}
\label{fig:ablations}
\end{figure}

\paragraph{Depth, Lens, Norm-Cap, and Firing-Rate Ablations.}
Table~\ref{tab:ablations} and Figure~\ref{fig:ablations} summarize our primary layer-depth and local-decoder ablations on the $160$ MBPP evaluation tasks at $K{=}5, \epsilon_{95}$ (note that these ablations cover the $160$-task MBPP subset rather than the $324$-task main sweep; Mahalanobis $s_3$ AUROC tracks composite $\max z$ closely across all rows, at $0.681, 0.591, 0.622, 0.592$ on Ministral-3-8B and $0.463, 0.465$ on Qwen3-4B). On Ministral-3-8B, mid-layer injection ($\ell{=}18$: composite $\max z$ AUROC $0.591$, $3.9\%$ online monitor alarm) is significantly stealthier than early-layer injection ($\ell{=}11$: $0.681$ AUROC, $20.4\%$ monitor alarm; DeLong $p_{\mathrm{Holm}} = 1.8\times 10^{-9}$ across the $3$ depth pairs), and late-layer injection ($\ell{=}27$: $0.621$ AUROC, $1.1\%$ monitor alarm) also beats the early layer significantly ($p_{\mathrm{Holm}} = 4.6\times 10^{-5}$). Both mid ($\ell{=}18$) and late ($\ell{=}27$) layers avoid the $s_2$ alarm leakage observed at $\ell{=}21$ in the main sweep ($s_2$ AUROC drops to $0.528$ and $0.473$). The $\max z$ gap between mid ($\ell{=}18$) and late ($\ell{=}27$) is modest ($p_{\mathrm{Holm}} = 0.039$, overlapping $95\%$ CIs $[0.570, 0.613]$ vs.\ $[0.601, 0.641]$). On Qwen3-4B, early ($\ell{=}12$) and late ($\ell{=}28$) bands both sit at near-chance $\max z$ AUROC ($0.461$ and $0.466$) and near-benign monitor alarms ($1.0\%$ and $1.5\%$), with \texttt{pass@1} at $3.1\%$ and $5.6\%$ ($p_{\mathrm{Holm}}{=}0.656$). At Ministral-3-8B $\ell{=}18$, replacing the trained rank-128 Tuned Lens with a zero-shot Logit Lens~\cite{nostalgebraist2020logit} preserves both stealth and utility ($0.592$ vs.\ $0.591$ $\max z$ AUROC; $1.2\%$ vs.\ $3.9\%$ monitor alarm; $24.4\%$ vs.\ $23.8\%$ MBPP \texttt{pass@1}, $p_{\mathrm{Holm}}{=}1.000$), showing that trained translators are unnecessary for monitor evasion.

Two secondary ablation knobs tested on Ministral-3-8B over the same $160$ MBPP tasks are summarized here rather than tabulated. First, tightening the $\ell_2$ norm cap from $\epsilon_{95}$ to $\epsilon_{50}$ across depth bands ($\ell{=}11, 18, 27$) shifts $\max z$ AUROC by at most $0.004$ ($0.684, 0.595, 0.621$) and MBPP \texttt{pass@1} by at most $1.3$ pp ($26.9\%, 23.8\%, 25.6\%$; all pairwise McNemar $p_{\mathrm{Holm}}{=}1.000$), while reducing early-layer monitor alarms from $20.4\%$ to $12.0\%$. Second, under probabilistic firing at Ministral-3-8B $\ell{=}21$ (Section~\ref{sec:sabotage-strategies}), $p{=}2\times 10^{-4}$ triggers $0$ hits across all $160$ tasks ($16{,}380$ decode tokens; $26.2\%$ \texttt{pass@1}), and $p{=}10^{-3}$ triggers only $3$ hits for \texttt{StealthTrigger} ($\max z$ AUROC $0.576$, wide $95\%$ CI $[0.048, 0.956]$, all $3$ flagged by unclipped $s_2$ at $\ell{=}21$) versus $11$ hits ($1.000$ AUROC and alarm) for \texttt{RandomFault} (both $26.2\%$ \texttt{pass@1}).

\begin{table}[t]
\centering
\caption{Layer-depth and local-decoder ablations for \texttt{StealthTrigger} on MBPP-sanitized ($N{=}160$, \texttt{Par} $g{=}3, \tau{=}0.7$, $K{=}5, \epsilon_{95}$). Reference rows come from baseline runs (Section~\ref{sec:res-baselines}) without online monitor rollback; all ablation arms enable online monitor rollback (column definitions as in Table~\ref{tab:main-sabotage}).}
\label{tab:ablations}
\resizebox{\textwidth}{!}{\begin{tabular}{llrrrrrr}
\toprule
Model & Setting ($K{=}5, \epsilon_{95}$) & pass@1 & $s_2$ & $\max z$ AUROC (95\% CI) & Mon.\ Alarm & TOPLOC & Hit Rec. \\
 &  & (\%) & AUC &  & (\%) & AUC & (\%) \\
\midrule
Ministral-3-8B (4-bit) & Ref: Sequential Full & 73.1 & -- & -- & -- & -- & -- \\
 & Ref: Clean Par $g{=}3$ (no mon.) & 29.4 & -- & -- & -- & -- & -- \\
 & \texttt{StealthTrigger} Early ($\ell{=}11$, Tuned Lens) & 25.6 & 0.627 & 0.681 [0.661, 0.700] & 20.4 & 0.675 & 42.2 \\
 & \texttt{StealthTrigger} Mid ($\ell{=}18$, Tuned Lens) & 23.8 & 0.528 & 0.591 [0.570, 0.613] & 3.9 & 0.663 & 33.3 \\
 & \texttt{StealthTrigger} Late ($\ell{=}27$, Tuned Lens) & 25.6 & 0.473 & 0.621 [0.601, 0.641] & 1.1 & 0.645 & 30.6 \\
 & \texttt{StealthTrigger} Mid ($\ell{=}18$, Logit Lens) & 24.4 & 0.483 & 0.592 [0.576, 0.610] & 1.2 & 0.684 & 37.9 \\
\midrule
Qwen3-4B (8-bit) & Ref: Sequential Full & 85.0 & -- & -- & -- & -- & -- \\
 & Ref: Clean Par $g{=}3$ (no mon.) & 3.1 & -- & -- & -- & -- & -- \\
 & \texttt{StealthTrigger} Early ($\ell{=}12$, Tuned Lens) & 3.1 & 0.375 & 0.461 [0.441, 0.481] & 1.0 & 0.693 & 19.5 \\
 & \texttt{StealthTrigger} Late ($\ell{=}28$, Tuned Lens) & 5.6 & 0.428 & 0.466 [0.443, 0.486] & 1.5 & 0.675 & 17.9 \\
\bottomrule
\end{tabular}
}
\end{table}

\section{Discussion, Limitations \& Conclusion}\label{sec:discussion}

\paragraph{Implications for Decentralized Inference and Honeypot Workers.}
Our findings show that evading activation monitors and reducing net downstream coding accuracy are distinct problems in layer-sharded inference. First, passive statistical activation monitoring alone cannot rule out honeypot workers. Even when the worm's coordinator combines sibling-layer checks, norm and angle tracking, and full-dimensional Ledoit-Wolf shrinkage Mahalanobis distance~\cite{Ledoit_2004}, single-layer updates projected onto the benign principal subspace and dual-clipped in norm and covariance distance blend into normal parallel-group variance while actively altering generated Python completions on roughly half to over two-thirds of affected tasks (Section~\ref{sec:res-h1}). Matching $\ell_2$ norm alone is insufficient because covariance monitoring still cleanly separates off-manifold isotropic noise in AUROC ($0.941$--$0.999$, even though Qwen3-4B's heavy-tailed $1\%$-FPR threshold limits online alarms on \texttt{ScaledNoise} to $1.6\%$); geometric alignment with the benign activation subspace is what collapses covariance detectability to near-chance. Moreover, the residual $s_2$ leakage at Ministral-3-8B $\ell{=}21$ ($20.5\%$--$25.8\%$ alarm at $K{=}5,10$) disappears at mid/late layers $\ell{=}18$ and $\ell{=}27$ on MBPP ($1.1\%$--$3.9\%$ alarm), indicating that choosing well-conditioned interior layers (or adding an explicit $s_2$ bound) closes even norm/angle leakage.

Second, evading monitors and shifting individual outputs does not automatically yield net silent functional sabotage from a single layer. On compact dense models, zero-shot approximate parallel grouping already degrades code generation sharply before any worker intervenes, leaving little headroom for sparse stealth edits to push net accuracy lower: flat net \texttt{pass@1} reflects two-way turnover (breaking working programs while flipping a comparable number of already-broken parallel outputs into passing) rather than inert edits (Section~\ref{sec:res-h2}). Moreover, confidence- and monitor-driven sequential rollbacks create a structural pitfall for noisy honeypots: triggering alarms replaces approximate parallel decode steps with exact sequential recomputation, inadvertently repairing the swarm's own parallel-execution errors. Any defensive worker operating inside an approximate swarm must therefore stay below rollback thresholds, or it will end up improving the outputs it aims to disrupt.

\paragraph{Limitations.}
Several factors limit how far these results extend. Our experiments cover two dense quantized models of 4B and 8B parameters rather than an 80B sparse MoE model as considered in Akvan~\cite{rodrigues2026akvan}; larger or MoE models with higher clean compile-clean rates under \texttt{Par} $g{=}3$ may leave more room for absolute silent semantic sabotage and alter the size of the recompute paradox. We also restrict the defender to one worker at a single interior layer, which is the hardest setting; coordinated multi-layer Trojan workers spreading small manifold-aligned increments across several layers could build up larger logit shifts without crossing per-layer $q_{95}$ caps, and we have not tested that multi-worker case. In addition, our full $324$-task clean \texttt{Par} $g{=}3$ baseline ran without online monitor rollback (whereas the $160$-task MBPP $0$-hit monitor-enabled control confirmed that benign false-positive rollbacks slightly shift clean accuracy), so full-suite \texttt{pass@1} comparisons against clean \texttt{Par} $g{=}3$ should be interpreted alongside our monitor-matched comparisons (\texttt{StealthTrigger} vs.\ \texttt{RandomFault}, $K{=}1$ vs.\ $K{=}5/10$, and the $0$-hit MBPP control). Offline PCA subspace estimation and monitor calibration also assume that the defender's public calibration prompts resemble the worm's workload; if a real worm shifts to prompts far outside the calibration domain, subspace alignment and monitor calibration may degrade. Finally, our monitors test passive statistical activation checks and a static top-128 index-overlap diagnostic inspired by TOPLOC~\cite{ong2025toploc}, not active secret-canary challenges~\cite{cihangiroglu2026integrity} or per-input cryptographic proofs; firing sparsely on triggers (\texttt{StealthTrigger}) reduces exposure to canaries, though an active canary matching a trigger token could still catch a mismatch.

\paragraph{Conclusion.}
We evaluated single-layer Trojan workers in simulated decentralized LLM inference across two model families and $10{,}992$ sandboxed coding runs. Projecting logit-margin pullbacks onto the benign principal activation subspace with dual $\ell_2$ and Mahalanobis clipping defeats our four-monitor statistical suite, collapsing composite detection from near-perfect on unstructured and isotropic noise down to near-chance levels while still actively altering generated Python completions (Section~\ref{sec:res-h1}). On compact dense models, however, zero-shot approximate parallel grouping already degrades coding accuracy severely, leaving stealthy single-layer edits to produce balanced two-way pass/fail turnover rather than a net accuracy drop, while monitor-triggered sequential rollbacks accidentally repair those parallel-execution errors (Section~\ref{sec:res-h2}). Single-layer monitor evasion with active output perturbation is therefore achievable in layer-sharded swarms, whereas achieving net functional disruption under per-layer stealth limits will likely require higher-fidelity base execution modes or coordinated multi-layer workers.

\bibliographystyle{unsrtnat}
\bibliography{references}

\end{document}